\documentclass[10pt,twocolumn,letterpaper]{article}

\usepackage[pagenumbers]{cvpr} % To force page numbers, e.g. for an arXiv version

\usepackage{microtype}

\renewcommand{\paragraph}[1]{\vspace{.5em}\noindent\textbf{#1.}}

\usepackage{cuted}
\usepackage{currfile}
\usepackage{capt-of} % dla \captionof
\usepackage{caption}  % dla \captionsetup

\definecolor{cvprblue}{rgb}{0.21,0.49,0.74}
\usepackage[pagebackref,breaklinks,colorlinks,allcolors=cvprblue]{hyperref}

\def\confName{CVPR}
\def\confYear{2027}

\title{ICCF: Learning In Context Consistent Features via Discriminative Objective}

\author{Bartosz Świrta\textsuperscript{1,4} \quad Mikołaj Zieliński\textsuperscript{2,3,5} \quad Grzegorz Wilczyński\textsuperscript{2,4} \\
Dominiki Belter\textsuperscript{3} \quad Przemysław Spurek\textsuperscript{2,4} \quad Tomasz Trzciński\textsuperscript{1,4}\\[1ex]
\textsuperscript{1}{\small Warsaw University of Technology} \qquad \textsuperscript{2}{\small Jagiellonian University} \qquad \textsuperscript{3}{\small Poznan University of Technology} \\ [0.2em]
\textsuperscript{4}{\small IDEAS Research Institute} \qquad \textsuperscript{5}{\small Jagiellonian Center for Artificial Intelligence}}

\begin{document}
\maketitle

\begin{strip}
\centering
\includegraphics[width=\linewidth]{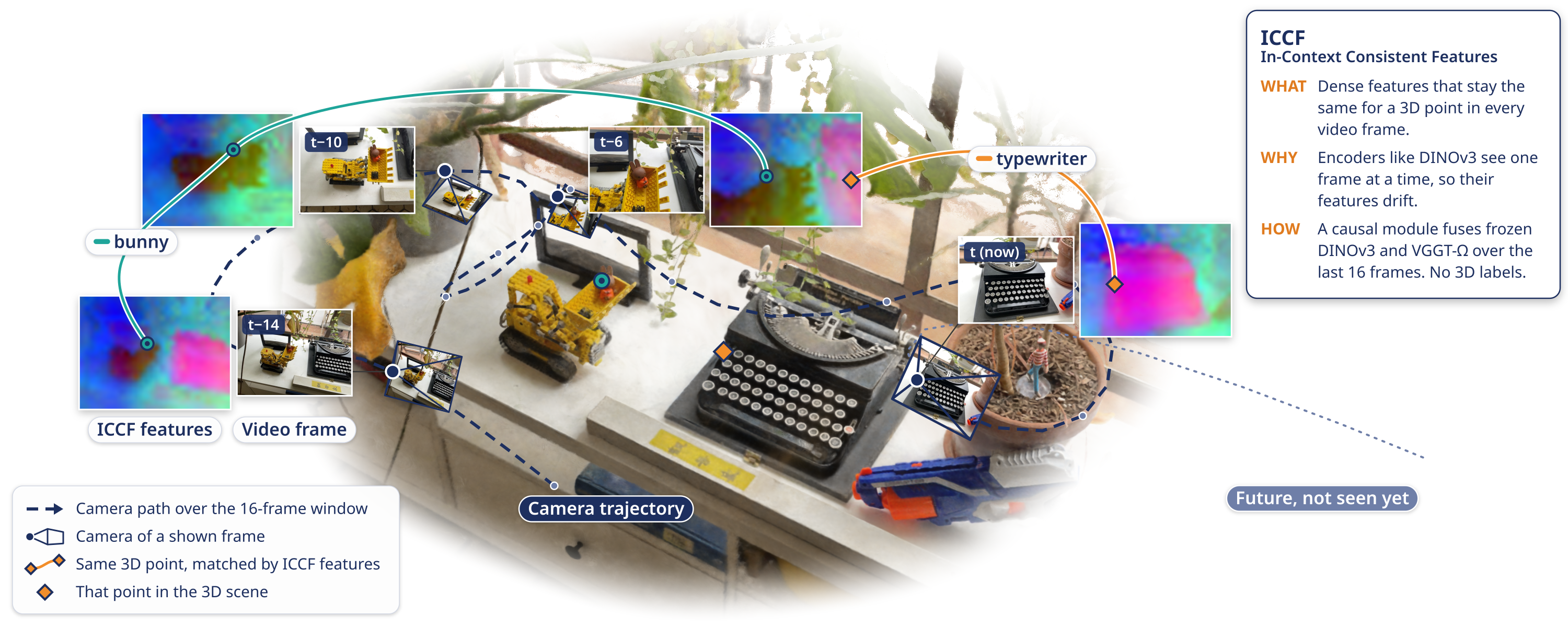}
\captionsetup{hypcap=false}
\captionof{figure}{\textbf{ICCF} is a framework for learning \textit{\textbf{I}n \textbf{C}ontext \textbf{C}onsistent \textbf{F}eatures} from RGB stream. It utilizes small, causal module, that enriches semantic features of frozen single-view model with geometric features of 3D reconstruction model, producing features that stay consistent in 3D space.}
\captionsetup{hypcap=true}
\label{fig:\currfilebase}%
\end{strip}

\begin{abstract}

Modern computer vision and scene understanding has been heavily influenced by potent image encoders, such as DINO family. Outside of high level tasks, they become important part of multi-view geometry estimation models. While very capable, reliable scene understanding requires the model to be able to infer using context rather than single view. In this work, we introduce a framework for fusing semantic and geometric features from 2D visual model and reconstruction model respectively, to obtain in context 3D consistent features. Through our discriminative objective, we train small neural network to learn features that are both locally distinctive and 3D consistent within context window. At the same time, learned features are enforced to stay aligned with the feature space of original image encoder to retain their high level properties. Our method is causal by design and can be trained in self-supervised regime, providing needed flexibility. To demonstrate capabilities of our approach, we evaluate it on the comprehensive set of experiments spanning: feature matching, label propagation, segmentation, 3D lifting and camera pose estimation. Across those, our method produces informative features that can be reliably correlated across context, working in both 2D and 3D regime. The project page is available under: \url{https://swirtab.github.io/ICCF/}

\end{abstract}    
\section{Introduction}
\label{sec:intro}

Visual systems need to work in environments where data come in online fashion (e.g. agent traversing space). This requires that features produced along trajectory need to agree semantically and geometrically \cite{chen-2022-semantic-slam-survey, lai-2022-semantic-vslam-survey}.

Pre-trained, foundation image encoders \cite{oquab-2024-dinov2, simeoni-2025-dinov3} became widely adopted, general purpose visual backbones. Their features proved to be invaluable for wide range of tasks, such as: classification, detection, depth estimation, matching and semantic segmentation. In fact, they became the crucial element of many methods in modern computer vision. However, they are trained and operate in single-view setting, thus their 3D coherence is limited. Notably, features extracted from different views on the same 3D space, exhibit varying degree of alignment \cite{el-2024-probing-3d, you-2025-mef}. Essentially, they are unable to reliably produce discriminative features under multi-view conditions. This greatly limits their usability for 3D vision tasks, where features consistency in 3D is crucial to associate information across space.

To address this limitation numerous approaches emerged. One line of work seeks to use intermediate 3D representation that will act as multi-view supervision. To this end, most prominent methods utilize 3D Gaussian Splatting (3DGS) \cite{kerbl-2023-3dgs}, which construct 3D representation that minimizes photometric loss from novel-views renders. By lifting 2D features into 3D and rendering them from new camera angles, those methods are able to provide rich supervision signal \cite{yue-2024-fit3d, shavin-2026-snd}. However, they suffer from feature over-smoothing which is an inherent problem of 3DGS representation. As a result, features become less discriminative, which hinders correspondence-based tasks.

Another line of work focuses on learning robust features via 3D aware fine-tuning \cite{you-2025-mef}. They tune models to obtain better multi-view correspondence. While effective for tasks that require pristine descriptors, it weakens semantics of original model \cite{kwak-2026-ddms}. At the same time, resulting model is limited by single-view operation mode. Naturally, this points us to multi-view geometry estimation models \cite{lin-2026-da3, wang-2026-vggtomega}. It has been shown, that their intermediate layers encode information crucial for 3D reasoning \cite{bratulic-2025-geometric_understanding}, such as correspondence and geometric cues. Concurrent to ours, DDMS \cite{kwak-2026-ddms} uses such models to train multi-view teacher, that is used as 3D aware supervisor. They utilize ranking-based objective, \textit{Smooth-AP} \cite{brown-2020-smoothap} and further distill the teacher model into single-view student. This does not solve the online multi-view problem, as model assumes complete and static information about the scene.

To address online, multi-view setting, we propose to train only small neural network, which we call \textit{alignment module}. It utilizes features from image encoder and geometry estimator to produce features, 3D consistent in context window. We leverage strong semantic and geometric priors of foundational models and route them through transformer architecture as $V$ and $K$ values. We introduce \textit{warped-temporal global attention} mechanism, which allows the model to attend to tokens along camera trajectory regardless of their position in each image. Combined with ranking-based objective \cite{brown-2020-smoothap}, this encourages features at the same 3D position to rank above close candidates. Furthermore, we perform anchoring of learned features, to keep them close to original image encoder space. Our solution is causal by design and can be trained using label free datasets. We demonstrate capabilities of our approach, by evaluating it on the comprehensive set of experiments spanning: feature matching, label propagation, segmentation, 3D lifting and camera pose estimation. Across those, our method maintains strong performance, providing better 3D agreement with the same high level properties and introducing needed flexibility. 

In summary our main contributions are as follows:
\begin{itemize}
    \item We introduce label free framework for learning features that are 3D coherent across context window. It uses of-the-shelf models and small trainable \textit{alignment module}.
    \item Our method is causal and operates on RGB stream via sliding-window.
    \item Using \textit{warped-temporal global attention}, ranking-based objective and anchoring, we learn features that maintain strong performance across wide range of tasks. 
\end{itemize}
\section{Related Works}
\label{sec:related-works}

% I put it here so that figure is higher in the manuscript
\begin{figure*}[t]
  \centering
  \includegraphics[width=\textwidth]{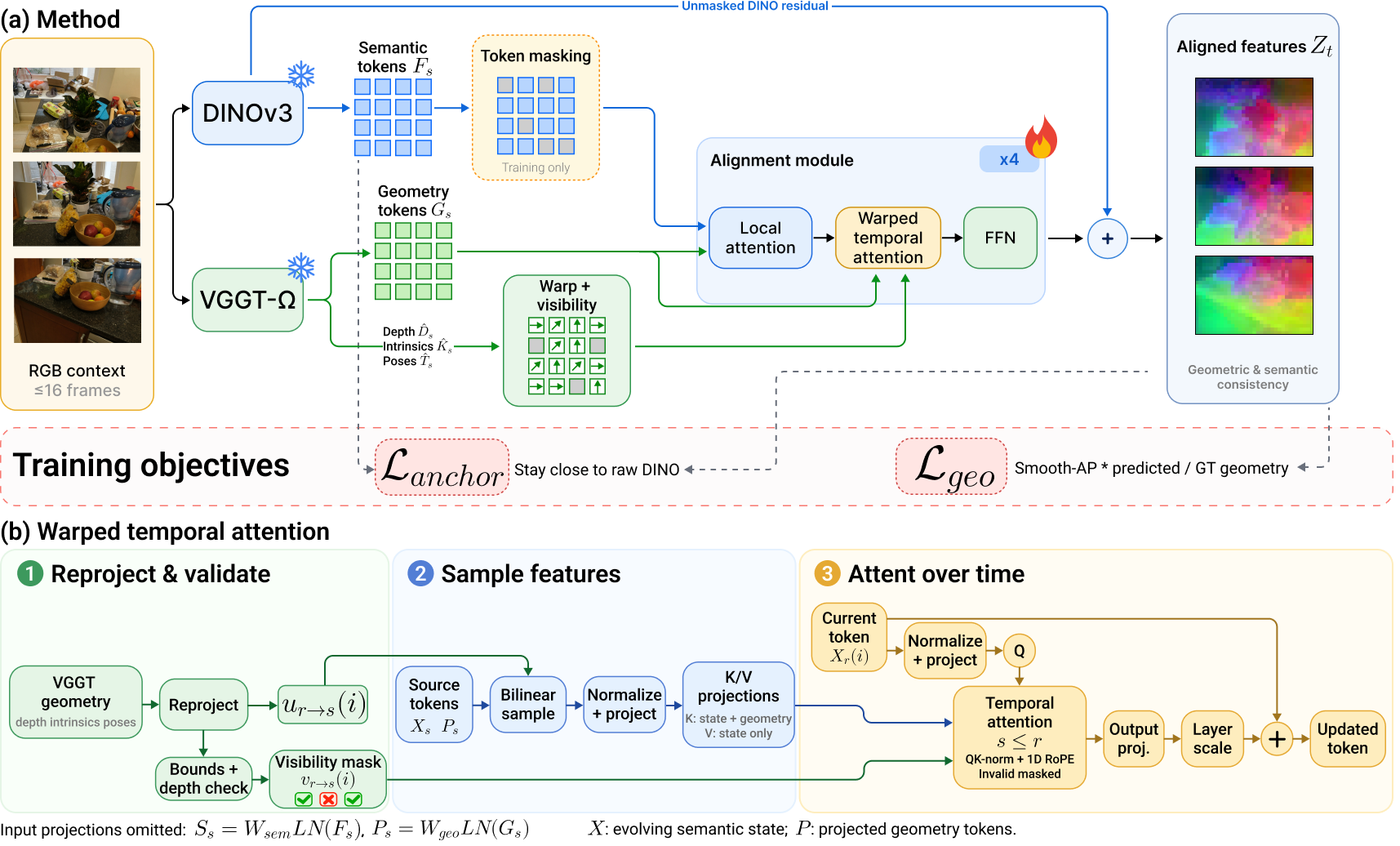}
  \caption{Overview of our method. (a) The alignment module combines frozen semantic and geometric features to produce 3D-consistent features while preserving the original semantic space. (b) Warped-temporal global attention reprojects query patches into source frames, samples features at the projected locations, and attends over valid observations.}
  \label{fig:method-overview}
\end{figure*}

\paragraph{3D awareness of visual foundation and geometry models}
Foundational image encoders such as \textit{CLIP} \cite{radford-2021-clip} and the \textit{DINO} family \cite{caron-2021-dino, oquab-2024-dinov2, simeoni-2025-dinov3} have become general-purpose visual backbones. Their dense features serve as off-the-shelf descriptors, used across different computer vision tasks, such as segmentation \cite{hamilton-2022-stego} and point tracking \cite{tumanyan-2024-dinotracker}. Their quality and flexibility make them crucial element of multitude kinds of 3D pipelines, starting from matching \cite{edstedt-2024-roma}, through odometry \cite{azhari-2025-dinovo} ending on 3D scene understanding \cite{peng-2023-openscene, kerr-2023-lerf}. However, these encoders, being trained under single-view regime have limited 3D awareness \cite{el-2024-probing-3d, you-2025-mef}. Features of the same 3D point observed from different viewpoints are only weakly aligned, and correspondence quality drops under large viewpoint changes.
In parallel, multi-view geometry estimators have replaced per-scene optimization with feed-forward prediction. Building on cross-view pre-training \cite{weinzaepfel-2022-croco}, \textit{DUSt3R} \cite{wang-2024-dust3r} and \textit{MASt3R} \cite{leroy-2024-mast3r} regress point maps from image pairs, while \textit{Depth Anything 3} \cite{lin-2026-da3}, $\pi^3$ \cite{wang-2025-pi3} and \textit{VGGT-}$\Omega$ \cite{wang-2026-vggtomega} jointly infer depth, point maps and camera poses from many views, with \textit{CUT3R} \cite{wang-2025-cut3r} doing so in a streaming fashion. It has been shown, that their intermediate layers encode geometric cues \cite{bratulic-2025-geometric_understanding}. Unfortunately, because of their training objective, they lack semantic understanding. Our work builds upon observation, that each type of models excel in their specific area. Thus, we keep a foundation encoder and a geometry estimator frozen and treat them as complementary sources of semantic and geometric priors.

\paragraph{3D-aware distillation via proxy 3D representations}
A prominent line of work lifts 2D features from image encoders into an explicit 3D representation and uses it as a multi-view supervision. Early works used neural radiance fields as intermediate representation \cite{tschernezki-2022-n3f,kobayashi-2022-dff,kerr-2023-lerf}, with later adopting 3D Gaussian Splatting for efficiency \cite{zhou-2024-feature3dgs, qin-2024-langsplat, marrie-2025-ludvig}. \textit{FiT3D} \cite{yue-2024-fit3d} takes it further by updating underlying image encoder: \textit{DINOv2} features are lifted into per-scene 3D Gaussians, rendered from novel views, and used as targets to fine-tune the 2D encoder. \textit{Splat and Distill (SnD)} \cite{shavin-2026-snd} removes the costly per-scene optimization by building the teacher on a feed-forward 3DGS pipeline \cite{chen-2024-mvsplat}, and further improves dense semantic transfer with mask-aware feature upsampling and blending. Because the supervision comes from a reconstruction that minimizes reprojection error, these methods effectively average features of the same surface across views. This yields multi-view agreement, but also causes the over-smoothing of the representation, which makes the features less discriminative \cite{kwak-2026-ddms}. In contrast, our approach operates fully in latent space of geometry estimator model, without any explicit 3D representation and trains with discriminative objective.

\paragraph{3D-aware distillation via 3D objectives and 3D-aware teachers}
Another line of work uses correspondence-based objectives. \textit{MEF} \cite{you-2025-mef} fine-tunes \textit{DINOv2} with a ranking-based Smooth-AP \cite{brown-2020-smoothap} loss on ground-truth correspondences. This improves multi-view correspondence, but also weakens semantics of original model. Other works distill knowledge from 3D-aware teachers into a 2D encoder. One of such works, \textit{DUNE} \cite{sariyildiz-2025-dune} merges three heterogeneous pre-trained vision models as teachers, into a single universal encoder. Concurrent to ours, \textit{DDMS} \cite{kwak-2026-ddms} fuses 2D features with features from intermediate layers of a frozen multi-view geometry model into a multi-view teacher. It utilizes the same ranking-based objective as \textit{MEF}, and distills the teacher into a single-view student. This improves results with respect to previous works, but discards the multi-view reasoning of the teacher at inference time, is offline (3D aware teacher reasons over unordered set of views with bidirectional attention), and relies on posed multi-view RGB-D data for supervision during training. Our method does not re-train foundational models, is multi-view and applicable for streaming input. Additionally, our framework can be effectively trained without ground-truth 3D annotations.
\section{Method}
\label{sec:method}

Throughout the work we assume monocular RGB stream $I_t$, where $t \ge 1$. We want to extend 2D visual model with context, $\mathcal{C} = \{ I_{t-L+1}, \dots, I_t \}$. That is, given current frame $I_t$, every patch token of this frame needs to agree with patch tokens from previous frames, that correspond to the same point in 3D space. We want such tokens to remain close to the embedding space of the original 2D visual model, to keep high level semantics. We achieve this by training a lightweight \emph{alignment module} that sits on top of two frozen models, an image encoder supplying semantic information and a multi-view geometry model supplying geometric information routing, see \cref{fig:method-overview}.

\subsection{Frozen models}
\label{sec:method:frozen-models}

\paragraph{Input}
Our method takes two inputs: features from 2D visual model and features from geometry estimator model. We refer to them as \emph{semantic stream} and \emph{geometric stream} respectively. 

A frozen image encoder $E_\text{sem}$ processes each frame $s$ independently, outputting set of patch tokens $\mathbf{F}_s = E_\text{sem}(I_s) \in \mathbb{R}^{N \times C_s}$. Those carry semantic information that we want to retain.

A frozen multi-view geometry model $E_\text{geo}$ processes the whole window jointly and returns, for every frame $s$ in $\mathcal{C}$, patch tokens $\mathbf{G}_s \in \mathbb{R}^{N \times C_g}$, a depth map $\hat{D}_s$, intrinsics $\hat{\mathbf{K}}_s$ and extrinsics $\hat{\mathbf{T}}_s$. We use those for \emph{warped-temporal global attention}, see \cref{sec:method:alignment-module}.

\subsection{Alignment module}
\label{sec:method:alignment-module}

\emph{Alignment module} is transformer-based architecture consisting of $B=4$ blocks, each applying local attention, followed by \emph{warped-temporal global attention} and an MLP. Each block produces offset of its input scaled with learned \textit{LayerScale}. Semantic stream is provided as $V$ in local attention and geometric stream fused with evolving state as $K = f(\mathbf{k}^\text{state}, \mathbf{k}^\text{geo})$. Fusing  is an optional element, see ablation \cref{sec:experiments}. $Q$ is an evolving state that is initialized with semantic tokens at the input of the first block. For details see \cref{sec:supp:impl-details}.

\paragraph{Local attention}
We use standard approach also called \textit{frame-wise self-attention} \cite{wang-2025-vggt}. It allows each patch token to attend to every patch token of the same frame. It can be seen as a re-mixing of the semantic tokens using geometry-informed weights.

\paragraph{Warped-temporal global attention}
The temporal stage allows tokens representing the same 3D point to attend to each other throughout context window. Typical approach to the problem is to attend to patch tokens from previous frames that have the same spatial location \cite{Bertasius-2021-is-space-time-attn-all-you-need}. This limits model capabilities, as under camera motion, the same spatial locations will correspond to different positions in 3D space. We instead extend trajectory attention \cite{patrick-2021-motionformer} from 2D motion paths to 3D point tracks.

Let $\mathbf{X}_s$ be the evolving state of frame $s$, $\mathbf{P}_s$ be geometric embeddings of frame $s$. 

For a query frame $r$ at time $t_r$ and a source frame $s$ at time $t_s$, so that $t_s < t_r$ in the window, we reproject every patch token of $r$ using estimated depth and camera parameters, into frame $s$. We use standard pinhole formula. The candidate at $s$ is \emph{valid} if it lies inside the grid, in front of the camera, and agrees with the depth predicted for source frame at that location, with a relative tolerance $\epsilon = 0.05$. The test removes out-of-view and occluded candidates and, as a side effect, estimates moving regions, whose depth no longer agrees with a rigid warp. Despite that, we still work under \textit{static-scene} assumption, as this is not definitive solution to the problem, see \textit{Ablation} in \cref{sec:experiments}. The query's own frame is always passed with the identity warp, $\mathbf{u}_{r \to r}(i) = \mathbf{c}_i$, $\nu_{r \to r}(i) = 1$, where $\mathbf{u}$ is warp between two frames and $\nu$ is a visibility mask. By doing so, every query has at least one key. For visualization see \cref{fig:method-overview}b, section $1$.

This is followed by attention mechanism, which reads, from every earlier frame, the state at the warped location with bilinear interpolation,

\begin{equation}
    \begin{aligned}
        \tilde{\mathbf{x}}_{r \leftarrow s}(i) = \mathrm{bilerp}\big(\mathbf{X}_s, \mathbf{u}_{r \to s}(i)\big) \\
        \tilde{\mathbf{p}}_{r \leftarrow s}(i) = \mathrm{bilerp}\big(\mathbf{P}_s, \mathbf{u}_{r \to s}(i)\big)
    \end{aligned}
\end{equation}, and attends along the track using the query 

\begin{equation}
    \mathbf{q}^\text{state}_i = \mathrm{LN}(\mathbf{X}_r(i)).
\end{equation} 
We apply 1D RoPE on the frame index, so it depends only on the temporal offset $r - s$. See \cref{sec:supp:impl-details} in supplementary for details. For visualization see \cref{fig:method-overview}b, section $2$ and $3$.  

Unlike local attention, temporal values are the evolving state, so information aggregated along a track in one block is shared with the next. Because each query frame has its own warp into every source frame, keys and values are no longer shared along a fixed grid column; rather they are gathered per query frame. 

\paragraph{Output} 
\emph{Alignment module} output is added to the tokens of 2D visual model, forming embedding $\mathbf{Z}_t$, see \cref{eq:output} in supplementary and \cref{fig:method-overview}.

\subsection{Causality and streaming}
\label{sec:method:causality}

\paragraph{Causality of the module}
$\mathbf{Z}_t$ depends only on $\{\mathbf{F}_s, \mathbf{G}_s\}_{s \le t}$ and on the warps $\mathbf{u}_{r \to s}, \nu_{r \to s}$ with $s \le r \le t$, each of which is computed from the predicted geometry of frames $r$ and $s$. Thus, causality is enforced by restricting the key set, which also limits amount of computation on the temporal path.

\paragraph{Causality of the pipeline}
At inference, $E_\text{geo}$ runs on the context window that ends at the newest frame, and $\mathbf{Z}_t$ is read from the last position. Hence $\mathbf{Z}_t$ is a function of $I_{t-L+1}, \dots, I_t$ only, and the system can run on a live stream with a fixed memory of $L$ frames.

\paragraph{Single forward pass over context is enough}
Because the module is causal, a single forward pass over a context window yields, at index $t$ of this window, exactly the output a streaming system would produce after seeing frames up to $t$. Therefore during training, single forward pass supervises all ordered pairs of frames. This also covers cold-start, where context window is not fully filled. 

\section{Implementation}
\label{sec:implementation}

\paragraph{Data preparation}
We train exclusively on ScanNet \cite{dai-2017-scannet} and follow their official split. From every scan we decode $128$ frames sampled uniformly from the video frames, with corresponding sensor depth, intrinsics and extrinsics. Both frozen models have been run over whole dataset. For the visual encoder we use DINOv2-B without registers \cite{oquab-2024-dinov2} and DINOv3 ViT-B \cite{simeoni-2025-dinov3}. We exclusively use output features. For geometry estimator we use VGGT-$\Omega$ \cite{wang-2026-vggtomega}, specifically reproduction checkpoint, from which we also save predicted depth $\hat{D}_s$ and cameras $\hat{\mathbf{K}}_s, \hat{\mathbf{T}}_s$. We have experimented with usage of features from different layers. Layer 15 features were the most discriminative, thus were used in our method. We provide results for those in every experiment. Frames are resized so that the patch tokens centers of both models are aligned and form one shared $22 \times 30$ patch grid, set by the $16$\,px patches of VGGT-$\Omega$. 

\paragraph{Sampling}
A training sample is a window of $L = 16$ consecutive frames ending at frame $t$. When $t < L$, the window holds only the $t$ frames that exist, which reproduces the cold start of a live stream.

\paragraph{Loss function}
We use Smooth-AP \cite{brown-2020-smoothap}, with relevance defined by 3D distance. We chose this loss due to its performance on similar settings \cite{you-2025-mef}. Let $c_{ij} = \cos\big(\mathbf{Z}_r(i), \mathbf{Z}_s(j)\big)$ be the similarity between query patch $i$ of frame $r$ and candidate patch $j$ of frame $s$, and $d_{ij} = \lVert \mathbf{y}_r(i) - \mathbf{y}_{r \leftarrow s}(j) \rVert$ their 3D distance.
Every patch of frame $s$ with valid depth is a candidate.
Candidates closer than $\tau_\text{pos} \delta_i$ form the positives $\mathcal{P}_i$, where $\delta_i = \frac{D_r(i)}{\bar{f}_r}$ is the footprint of query patch $i$ at its depth, with $\bar f_r$ the mean focal length of frame $r$ in patch units. Candidates farther than $\tau_\text{neg} \delta_i$ form the negatives $\mathcal{N}_i$, and the band in between is ignored. 

\begin{equation}
	\begin{aligned}
		R(j; \mathcal{S}) = 1 + \sum_{k \in \mathcal{S} \setminus \{j\}} \sigma\!\left(\frac{c_{ik} - c_{ij}}{\tau}\right) \\
		\mathrm{AP}_i = \frac{1}{|\mathcal{P}^\star_i|} \sum_{j \in \mathcal{P}^\star_i} \frac{R(j; \mathcal{P}_i)}{R(j; \mathcal{P}_i \cup \mathcal{N}_i)} \\
		\mathcal{L}_\text{geo} = \frac{1}{|\mathcal{Q}|} \sum_{i \in \mathcal{Q}} \big(1 - \mathrm{AP}_i\big),
		\label{eq:smooth-ap}
	\end{aligned}
\end{equation}
where $R(j; \mathcal{S})$ is a sigmoid relaxation of the rank of candidate $j$ within the set $\mathcal{S}$, $\sigma$ is the sigmoid function with temperature $\tau$, $\mathcal{P}^\star_i \in \mathcal{P}_i$ is a set of at most $16$ positives nearest to the query in 3D, $\mathcal{Q}$ the valid queries with at least one positive, over all pairs in the batch. We use $\tau = 0.01$, and $\tau_\text{pos} = 0.8$, $\tau_\text{neg} = 2.4$ patches, which is about $5$ and $15$\,cm at the median of patch size $6.2$\,cm.

To keep the aligned features in the embedding space of the 2D model, we employ an anchor term $\mathcal{L}_\text{anchor}$ in form of cosine distance between learned features and semantic features, averaged over all patches of all frames in the window,
\begin{equation}
	\mathcal{L}_\text{anchor} = \frac{1}{|\mathcal{C}|\, N} \sum_{s \in \mathcal{C}} \sum_{i=1}^{N} \Big(1 - \cos\big(\mathbf{Z}_s(i), \mathbf{F}_s(i)\big)\Big).
	\label{eq:anchor}
\end{equation}
Our final learning objective is defined as:
\begin{equation}
  \mathcal{L} = \mathcal{L}_\text{geo} + \lambda\, \mathcal{L}_\text{anchor}
\end{equation}
, with $\lambda = 0.5$.

\paragraph{Semantic masking}
To encourage the module to use the geometric stream during training, we replace a fraction of the semantic tokens with a mask. We apply masking in $4 \times 4$ blocks of the patch grid. Initially, fraction of masked tokens is $0.8$ and is annealed to $0$ over the first $75\%$ of training. 

\paragraph{Training}
The alignment module has $B = 4$ blocks with $12$ heads and an MLP ratio of $4$.
We train with AdamW \cite{loshchilov-2019-adamw}, $lr = 10^{-4}$, $\beta = (0.9, 0.98)$, weight decay $0.01$, $\epsilon = 10^{-9}$ and a batch of $4$ windows with gradient clipping at norm $1$. The learning rate follows the inverse-square-root schedule of \cite{vaswani-2017-attention}, $lr$ warms up over the first $5\%$ of a $30$k-step total train length.

\section{Experiments}
\label{sec:experiments}

% [moved] I put it here so that figure is higher in the manuscript
\begin{figure}
    \centering
    \subcaptionbox{\textbf{DINOv3} features result in a mismatch of object instances (\textit{red}) and repeating patterns (\textit{yellow}, \textit{blue}). \textbf{Ours} allows for consistent performance in both situations. \label{fig:tracks:bonsai}}{%
        \includegraphics[width=0.5\textwidth]{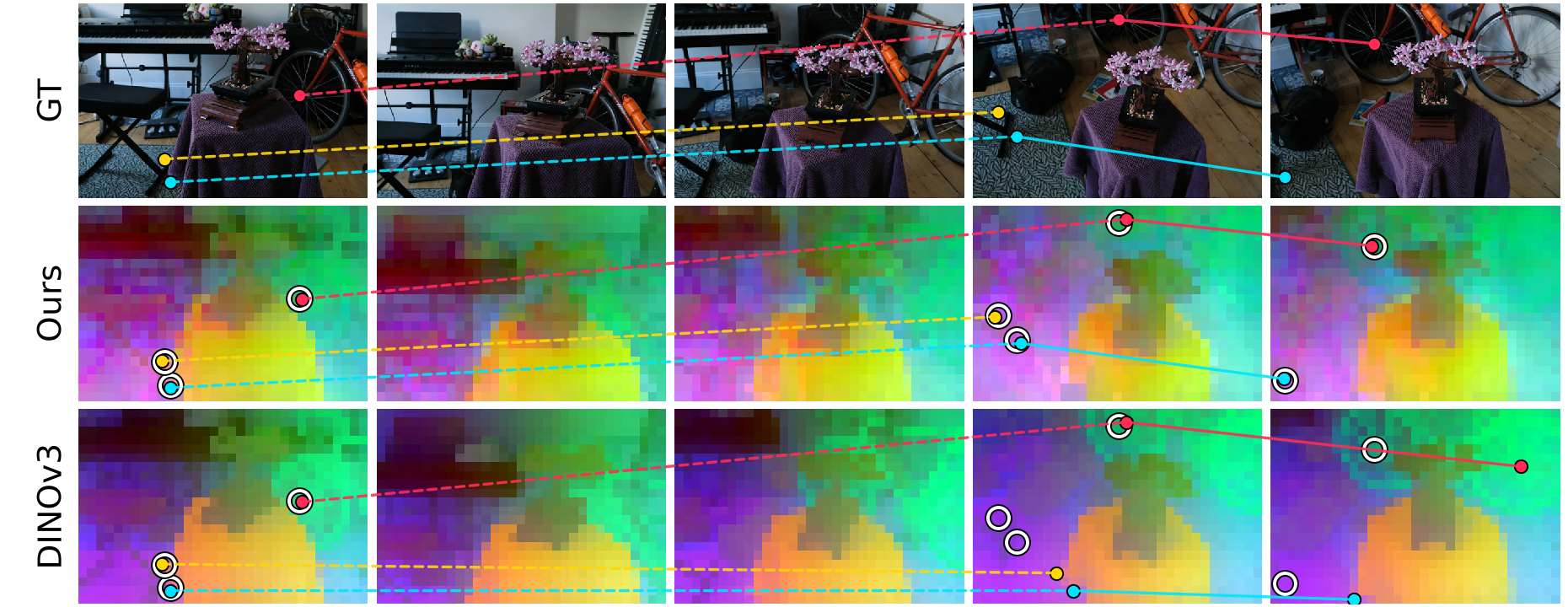}
    }
    \subcaptionbox{\textbf{DINOv3} features are not discriminative enough and the tracking point clearly drifts. \textbf{Our} allows for consistent performance. \label{fig:tracks:kitchen}}{%
        \includegraphics[width=0.5\textwidth]{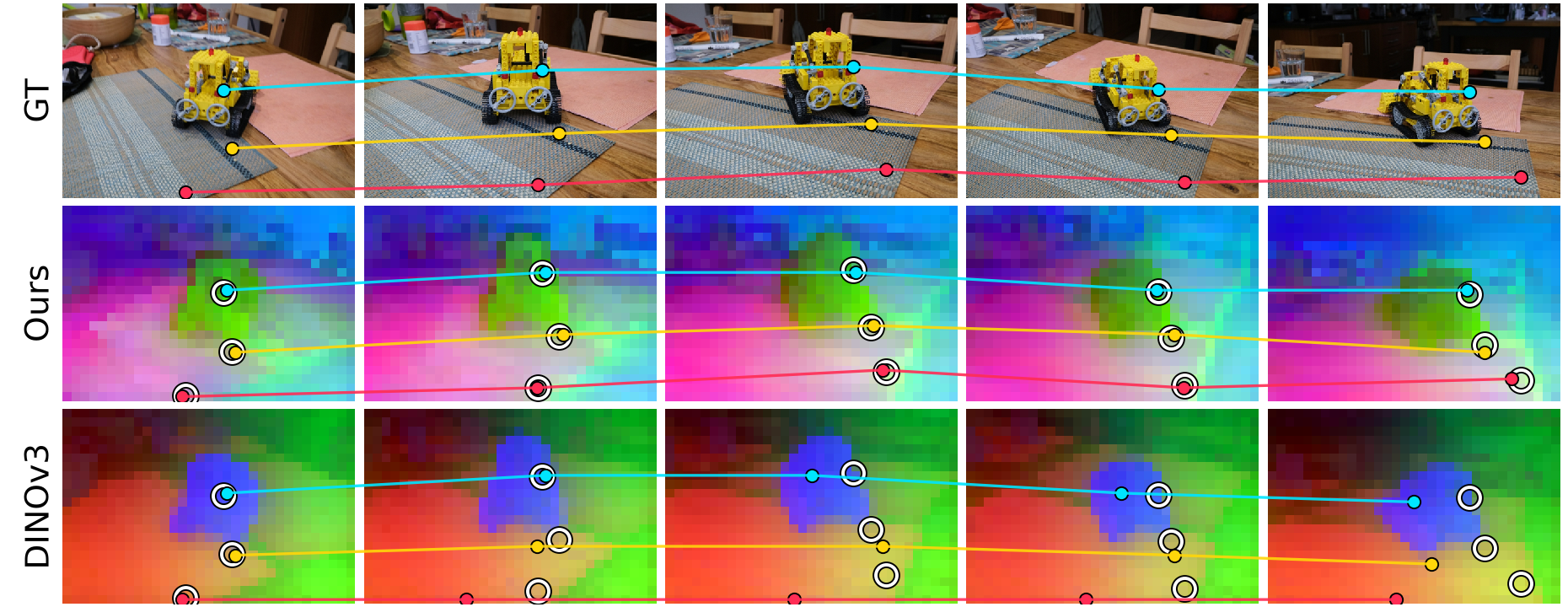}
    }
    \caption{\textbf{Comparison of tracking point tracking.} We project 3D points into 2D image (\textbf{GT}) and track them along sequence of frames. White circles represent where GT projection. Our method can reliably track 3D points (\textbf{Ours}), whereas 2D visual model (\textbf{DINOv3}) struggles, especially in uniform regions \cref{fig:tracks:kitchen}.}
    \label{fig:tracks}
\end{figure}

% [moved] I put it here so that figure is higher in the manuscript
\begin{table*}[t]
  \centering
  \small
  \setlength{\tabcolsep}{4pt}
  \begin{tabular}{@{}l ccccc cccc@{}}
    \toprule
    & \multicolumn{5}{c}{ScanNet-1500, 3D recall @ 10\,cm\,$\uparrow$} & \multicolumn{4}{c}{NAVI, 3D recall @ 2\,cm\,$\uparrow$} \\
    \cmidrule(lr){2-6} \cmidrule(lr){7-10}
    Method & 0--15$^\circ$ & 15--30$^\circ$ & 30--45$^\circ$ & 45--60$^\circ$ & 60--180$^\circ$ & 0--30$^\circ$ & 30--60$^\circ$ & 60--90$^\circ$ & 90--120$^\circ$ \\
    \midrule
    \multicolumn{10}{@{}l}{\textit{Geometry encoder (reference)}} \\
    \quad VGGT-$\Omega$, final block & 20.1 & 14.9 & 12.4 & 10.9 & 7.4 & 73.0 & 51.9 & 34.5 & 24.6 \\
    \quad VGGT-$\Omega$, block 15 & 26.1 & 21.1 & 19.1 & 17.5 & 13.0 & 88.5 & 78.0 & 64.1 & 54.1 \\
    \midrule
    \multicolumn{10}{@{}l}{\textit{DINOv2 ViT-B/14}} \\
    \quad DINOv2~\cite{oquab-2024-dinov2} & 19.7 & 13.6 & 11.7 & 9.4 & 6.6 & 88.4 & 70.5 & 48.0 & 35.0 \\
    \quad Warp-average & 26.7 & 21.0 & 19.6 & 17.1 & 11.4 & 91.7 & 83.0 & \textbf{67.1} & \textbf{53.5} \\
    \quad \textbf{Ours} & \textbf{32.9} & \textbf{28.5} & \textbf{26.2} & \textbf{23.9} & \textbf{17.4} & \textbf{93.2} & \textbf{83.2} & 67.0 & 52.5 \\
    % \quad \textbf{Ours, RGB-D$^\dagger$} & \textbf{33.4} & 28.3 & 25.9 & \textbf{24.1} & \textbf{18.2} & \textbf{94.2} & \textbf{85.1} & \textbf{69.4} & \textbf{54.9} \\
    \midrule
    \multicolumn{10}{@{}l}{\textit{DINOv3 ViT-B/16}} \\
    \quad DINOv3~\cite{simeoni-2025-dinov3} & 24.0 & 16.6 & 13.7 & 10.6 & 7.2 & 94.6 & 76.7 & 47.9 & 29.9 \\
    \quad Warp-average & 29.4 & 23.5 & 22.2 & 19.3 & 12.2 & 94.0 & 87.2 & 72.7 & \textbf{58.2} \\
    \quad \textbf{Ours} & 36.3 & 31.2 & 29.1 & 26.7 & 19.3 & 95.0 & 86.7 & 70.7 & 53.9 \\
    \quad \textbf{Ours, RGB-D$^\dagger$} & \textbf{36.8} & \textbf{31.4} & \textbf{29.7} & \textbf{26.8} & \textbf{20.2} & \textbf{95.8} & \textbf{88.3} & \textbf{73.9} & 57.1 \\
    \bottomrule
  \end{tabular}
  \caption{\textbf{Correspondence recall by camera rotation.}
    3D recall on ScanNet-1500 and NAVI, binned by the relative rotation between the two views; our method improves over the 2D visual model in every bin, with the largest relative gains at large viewpoint changes.
    \textbf{Bold}: best within each encoder group; $^\dagger$trained with sensor depth and ground-truth poses.}
  \label{tab:corr-binned}
\end{table*}

To demonstrate capabilities of our approach, we evaluate on the set of well established benchmarks spanning point correspondence, camera pose estimation and semantic tasks. As our frameworks role is to extend 2D visual models with context window, we compare against the frozen 2D model, a training-free \emph{warp-average} and against the patch tokens of VGGT-$\Omega$ itself as a reference. \emph{Warp-average} produces output by averaging patch tokens along trajectory obtained from VGGT-$\Omega$ warp. We introduce it as a naive approach to adding context to 2D models. We mark \emph{Ours} as the label-free variant and \emph{Ours, RGB-D} as variant trained with sensor depth and ground-truth poses (\cref{sec:implementation}). Both receive the same RGB only input at inference. Unless stated otherwise, the reported model is the checkpoint at step $30$k.

\paragraph{Correspondence}
This experiment measures whether patch tokens for corresponding 3D points match against two views and how this changes as a function of viewpoint change.
We use two datasets: ScanNet-1500 \cite{sarlin-2020-superglue}, the $1{,}500$ image pairs drawn from the ScanNet test split and NAVI \cite{jampani-2023-navi}, $136$ object-centric videos with annotated object geometry and camera poses. We follow the protocol of Probe3D \cite{el-2024-probing-3d}: for each pair we sample $1{,}000$ points in the first view, match them to the second view by nearest neighbor with a ratio test, and score each match by its 3D error under the ground-truth geometry. 
The published protocol gives each method two isolated images, which for our setting would be an equivalent of cold start, with empty context window. We therefore keep the pairs, the matching and the scoring unchanged, and only give each image the context it would have in a stream. On ScanNet, each pair of frames receives proceeding frames from the scan, at the spacing of our $128$-frame training sequences. On NAVI, the annotated video frames are on average $6.1^\circ$ of camera rotation apart, thus they do not require further sampling. Regardless of the dataset, image pairs are encoded in one window of $L = 16$ frames: the $8$ frames ending at the first image, followed by the $8$ frames ending at the second. The frozen 2D model ignores the window and is evaluated on the two images alone. Results are presented in \cref{tab:corr-binned}.

Our method substantially improves over the single-view 2D visual models across both datasets, achieving the largest gains at large viewing angle differences on ScanNet-1500. Performance of both variants is similar on ScanNet, with supervised variant pulling slightly ahead on NAVI. We note, that on NAVI, \emph{warp-average} is a competitive method, which we believe is due to the fact that this is an object centric dataset. 2D visual models encode surface properties. Thus, for small objects those (\ie surface features) would be similar across its geometry, making naive approach viable in this situation. Our learned features also pull ahead of features obtained from VGGT-$\Omega$ proving that fusing geometry and semantics yields better results than using either alone. For visualization see \cref{fig:tracks}

% [moved] I put it here so that figure is higher in the manuscript
\begin{table*}[t]
  \centering
  \small
  \setlength{\tabcolsep}{4.5pt}
  \begin{tabular}{@{}l cc cc cccc@{}}
    \toprule
    & \multicolumn{2}{c}{ScanNet-1500 recall\,$\uparrow$} & \multicolumn{2}{c}{NAVI recall\,$\uparrow$} & \multicolumn{4}{c}{Relative pose} \\
    \cmidrule(lr){2-3} \cmidrule(lr){4-5} \cmidrule(lr){6-9}
    Method & 2D @ 10\,px & 3D @ 10\,cm & 2D @ 5\,px & 3D @ 2\,cm & AUC@5$^\circ$\,$\uparrow$ & AUC@10$^\circ$\,$\uparrow$ & Med.\ $\Delta R$\,$\downarrow$ & Med.\ $\Delta t$\,$\downarrow$ \\
    \midrule
    \multicolumn{9}{@{}l}{\textit{Geometry encoder (reference)}} \\
    \quad VGGT-$\Omega$, final block & 7.6 & 15.1 & 2.6 & 44.3 & 0.2 & 1.3 & 18.2 & 42.4 \\
    \quad VGGT-$\Omega$, block 15 & 11.8 & 21.3 & 7.7 & 70.2 & 1.6 & 6.2 & 10.3 & 27.5 \\
    \midrule
    \multicolumn{9}{@{}l}{\textit{DINOv2 ViT-B/14}} \\
    \quad DINOv2~\cite{oquab-2024-dinov2} & 7.3 & 14.2 & 6.1 & 58.9 & 0.2 & 0.9 & 20.3 & 50.6 \\
    \quad Warp-average & 14.1 & 21.3 & 11.7 & 72.9 & 9.4 & 24.0 & 3.8 & 9.3 \\
    \quad \textbf{Ours} & \textbf{20.9} & \textbf{28.1} & \textbf{12.3} & \textbf{73.0} & \textbf{15.3} & \textbf{34.7} & \textbf{2.6} & \textbf{6.1} \\
    % \quad \textbf{Ours, RGB-D$^\dagger$} & 19.8 & \textbf{28.2} & 11.1 & \textbf{75.0} & 11.2 & 27.4 & 3.3 & 8.1 \\
    \midrule
    \multicolumn{9}{@{}l}{\textit{DINOv3 ViT-B/16}} \\
    \quad DINOv3~\cite{simeoni-2025-dinov3} & 9.0 & 17.1 & 7.1 & 60.5 & 0.6 & 2.5 & 16.4 & 42.1 \\
    \quad Warp-average & 15.4 & 23.7 & 12.2 & 77.3 & 8.7 & 22.5 & 4.0 & 10.3 \\
    \quad \textbf{Ours} & \textbf{23.8} & 30.9 & \textbf{15.7} & 75.7 & \textbf{15.8} & \textbf{35.0} & \textbf{2.6} & \textbf{6.1} \\
    \quad \textbf{Ours, RGB-D$^\dagger$} & 22.8 & \textbf{31.4} & 13.9 & \textbf{78.0} & 11.0 & 27.8 & 3.2 & 7.8 \\
    \bottomrule
  \end{tabular}
  \caption{\textbf{Geometric correspondence and relative pose.}
    2D and 3D recall on ScanNet-1500 and NAVI, and relative pose on ScanNet-1500; our method roughly doubles the recall of the 2D visual model on ScanNet and gives the best relative pose, where single-view 2D models fail.
    \textbf{Bold}: best within each encoder group; $^\dagger$trained with sensor depth and ground-truth poses.}
  \label{tab:geometric}
\end{table*}

\paragraph{3D awareness}
This experiment measures whether the gain in correspondence translates into a downstream geometric task, \ie if our features encode any form of geometric information. We calculate this using the same setting as above and measure recall in 3D space using $10$cm radius for ScanNet and $2$cm radius for NAVI. We also calculate error in 2D after reprojection with radius $10$px and $5$px respectively. 
For relative camera pose we follow the protocol of SuperGlue \cite{sarlin-2020-superglue} on ScanNet-1500 with minor alterations: features are upsampled to an $88 \times 120$ grid, matched by mutual nearest neighbor, and the relative pose is recovered from an essential matrix estimated with RANSAC, using $2$px threshold at the original $968 \times 1296$ resolution. We report the area under the pose error curve up to $5^\circ$ and $10^\circ$, and the median pose error for rotation and translation separately. The results are presented in \cref{tab:geometric}.

Our approach doubles the recall on ScanNet over single-view baseline. Similarly, it significantly improves the results for NAVI. As it was the case for \emph{correspondence} experiments, NAVI dataset is less demanding in this task, and seems to benefit mostly from smooth features, rather than direct geometric information. 

The most significant is \emph{relative pose} experiment, because it requires that the matches are spread across image and depth. Thus it cannot rely on texture cues, and needs to have certain level of 3D understanding. Single-view 2D visual models fail on this task, with naive \emph{warp-average} scoring higher. Our method outperforms both of those regardless of the variant, with self-supervised having the upper hand.

\paragraph{Semantics}
\label{par:experiments:semantics}
This experiment checks that the module keeps the high level semantics of the 2D visual model used in pipeline. To measure it we evaluate our method on \emph{video label propagation}, \emph{semantic segmentation} and \emph{semantics lifting to 3D}. 

For \emph{Video label propagation} we use DAVIS-2017 validation split \cite{pont-tuset-2017-davis}. We propagate the ground-truth masks of the first frame through the video by $k$-nearest-neighbor label propagation, following \cite{caron-2021-dino}. Every frame takes its labels from the first frame and the $7$ preceding frames, with $5$ neighbors and temperature $0.2$, at an input resolution of $960$px. We report the J\&F score with more metrics in supplementary. To give the module context, each frame is encoded in one window that starts with the first frame and continues with the frames that end at the current one ($L = 16$ in total). This way the labelled reference and the current frame are produced by the same forward pass as it would be done in streaming setting. Results are presented in \cref{tab:semantic}.

For \emph{semantic segmentation} we follow the linear-probe protocol on ScanNet \cite{kwak-2026-ddms, shavin-2026-snd, yue-2024-fit3d}. $1 \times 1$ convolution probe is trained on frozen features, with mIoU calculated at the resolution of the ground-truth labels on the validation split. We train two separate probes, one on the NYU40 classes \cite{silberman-2012-nyu} to which we will refer as ScanNet40, and one on the ScanNet200 classes \cite{rozenberszki-2022-scannet200}. Results are presented in \cref{tab:semantic}.

For \emph{semantics lifting to 3D}, the per-view class probabilities are averaged onto the vertices of the scene mesh and mIoU is computed over vertices. We reuse probes trained for \emph{semantic segmentation}. Results are presented in \cref{tab:semantic}.

\begin{table}[t]
  \centering
  \small
  \setlength{\tabcolsep}{3pt}
  \begin{tabular}{@{}l c ccc@{}}
    \toprule
    & DAVIS & \multicolumn{3}{c}{ScanNet mIoU\,$\uparrow$} \\
    \cmidrule(lr){3-5}
    Method & J\&F\,$\uparrow$ & NYU40 & ScanNet200 & 3D lift \\
    \midrule
    \multicolumn{5}{@{}l}{\textit{Geometry encoder (reference)}} \\
    \quad VGGT-$\Omega$, final block & 67.5 & 28.7 & 10.6 & 29.2 \\
    \quad VGGT-$\Omega$, block 15 & 74.4 & 39.9 & 18.5 & 38.7 \\
    \midrule
    \multicolumn{5}{@{}l}{\textit{DINOv2 ViT-B/14}} \\
    \quad DINOv2~\cite{oquab-2024-dinov2} & \textbf{73.4} & 44.5 & 22.1 & 44.2 \\
    \quad Warp-average & 58.5 & \textbf{47.8} & \textbf{24.6} & 44.4 \\
    \quad \textbf{Ours} & 67.0 & 45.9 & 22.4 & \textbf{44.6} \\
    % \quad \textbf{Ours, RGB-D$^\dagger$} & 71.1 & 45.6 & 22.2 & \textbf{45.2} \\
    \midrule
    \multicolumn{5}{@{}l}{\textit{DINOv3 ViT-B/16}} \\
    \quad DINOv3~\cite{simeoni-2025-dinov3} & \textbf{76.4} & 46.6 & 23.0 & 45.3 \\
    \quad Warp-average & 59.0 & \textbf{48.2} & \textbf{24.5} & 45.1 \\
    \quad \textbf{Ours} & 66.8 & 47.0 & 24.0 & 45.4 \\
    \quad \textbf{Ours, RGB-D$^\dagger$} & 72.6 & \textbf{48.2} & 24.2 & \textbf{46.6} \\
    \bottomrule
  \end{tabular}
  \caption{\textbf{Semantic properties.}
    Video label propagation on DAVIS, semantic segmentation and 3D lifting on ScanNet; our method matches or improves on the 2D visual model on ScanNet, but trails it on DAVIS, see \cref{sec:supp:davis} in supplementary.
    \textbf{Bold}: best within each encoder group; $^\dagger$trained with sensor depth and ground-truth poses.}
  \label{tab:semantic}
\end{table}

On ScanNet, our features match or slightly improve over the 2D visual model. For DINOv2, results improve both on ScanNet40 and ScanNet200. The same happens for DINOv3 variant. Supervised and unsupervised variants perform comparably, and both of them outperform features from geometry estimator model. Despite \emph{Warp-average} noting the best results, our goal was to enrich 2D features, without loosing high level capabilities, which is satisfied.

On DAVIS however, our method trails baselines. Upon further analysis we found that this is induced by warp; it is computed from VGGT-$\Omega$ depth and camera poses, so it can reliably route through time only on mostly static scenes. This holds on ScanNet, but not on DAVIS, where the segmented objects move independently of the camera switching. Background tokens are routed correctly, while tokens of small and fast moving objects are often routed off the object. Switching this path off at test time, without retraining, recovers $95\%$ of the gap to the 2D visual model. See \cref{tab:ablation-semantic}. Full analysis is provided in supplementary, \cref{sec:supp:davis}.

Overall, our method improves results on benchmarks which require discriminative yet consistent features. At the same time performance on semantic tasks stays competitive.

\paragraph{Ablation}
In above sections we showed that our framework consistently improves results for correspondence and geometric tasks compared to the single-view 2D visual encoder, while keeping high level semantics. We want to further test two components that route geometric information through our method: (1) temporal routing via attention, (2) routing streams via QKV values.

\begin{figure}[t]
  \centering
  \includegraphics[width=\linewidth]{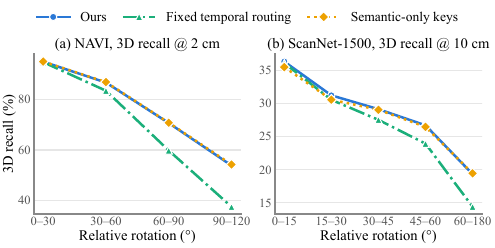}
  \caption{\textbf{Ablation: Correspondence, 3D recall by camera rotation.} Fixed routing yields worse results, with semantic only key variant performing similary to full method.}
  \label{fig:ablation-corr}
\end{figure}

Both ablations follow label-free (data, loss function, schedule) recipe and use DINOv3 as visual model. \emph{Fixed temporal routing} replaces warped-temporal global attention with the identity routing, so every token attends to the tokens at the same grid location in earlier frames, as in standard approach for space-time attention \cite{Bertasius-2021-is-space-time-attn-all-you-need}.
\emph{Semantic-only keys} removes the geometric stream from the keys, $\mathbf{k}_j = \rho_j(n_k(\mathbf{W}_k \mathbf{k}^\text{state}_j))$, so attention weights use only the evolving state. Both variants are evaluated on all benchmarks with the protocols above. Results are presented in \cref{tab:ablation-semantic,tab:ablation-geometric} and \cref{fig:ablation-corr}.

\begin{table}[t]
  \centering
  \small
  \setlength{\tabcolsep}{3pt}
  \begin{tabular}{@{}l ccc@{}}
    \toprule
    & ScanNet\,$\uparrow$ & NAVI\,$\uparrow$ & ScanNet\,$\uparrow$ \\
    \cmidrule(lr){2-2} \cmidrule(lr){3-3} \cmidrule(lr){4-4}
    Method & 3D @ 10\,cm & 3D @ 2\,cm & AUC@5$^\circ$ \\
    \midrule
    Fixed temporal routing & 29.7 & 67.7 & 5.5 \\
    Semantic-only keys & 30.4 & 75.9 & 15.9 \\
    \midrule
    \textbf{Ours} & 30.9 & 75.7 & 15.8 \\
    \bottomrule
  \end{tabular}
  \caption{\textbf{Ablation: geometric correspondence and relative pose.}
    3D recall on ScanNet-1500 and NAVI, and relative-pose AUC@5$^\circ$ on ScanNet-1500; \emph{Fixed temporal routing} yields worse results, with semantic only routing performing similarly to the full method.}
  \label{tab:ablation-geometric}
\end{table}

\begin{table}[t]
  \centering
  \small
  \setlength{\tabcolsep}{2.5pt}
  \begin{tabular}{@{}l c ccc@{}}
    \toprule
    & DAVIS & \multicolumn{3}{c}{ScanNet mIoU\,$\uparrow$} \\
    \cmidrule(lr){3-5}
    Method & J\&F\,$\uparrow$ & NYU40 & ScanNet200 & 3D lift \\
    \midrule
    Fixed temporal routing & 71.5 & 47.3 & 23.6 & 45.8 \\
    Semantic-only keys & 66.1 & 47.3 & 23.5 & 45.5 \\
    \midrule
    \textbf{Ours} & 66.8 & 47.0 & 24.0 & 45.4 \\
    \bottomrule
  \end{tabular}
  \caption{\textbf{Ablation: semantics.} Video label propagation on DAVIS, semantic segmentation and 3D lifting on ScanNet; All methods score similarly on semantic segmentation and 3D lifting. \emph{Fixed temporal routing} renders better results on DAVIS, which is in line with our findings, see \cref{par:experiments:semantics}, paragraph \emph{Semantics}.}
  \label{tab:ablation-semantic}
\end{table}

Without temporal routing, method performs worse on correspondence-based tasks, with semantic ones, staying within noise. We observe better results on \emph{video label propagation}, which is in line with our findings. Using only tokens from 2D model as keys, does not hurt the method. We thus treat is as optional element, but we believe keeping it may be beneficial when training on other datasets.

\section{Conclusion}
\label{sec:conclusion}

We introduced ICCF, a framework that combines frozen semantic and geometric models to learn discriminative, 3D-consistent features from a stream of images. By aligning observations within a causal context window, our method uses previous views to improve cross-view patch matching while retaining semantic information. Unlike approaches that distill 3D knowledge into a single-view encoder, ICCF retains access to multi-view context at inference, allowing features to adapt to the observed scene. This improves correspondence and camera pose estimation while preserving semantic segmentation and 3D lifting performance on ScanNet. Our framework thus supports online geometric and semantic scene understanding without retraining the foundation models or requiring ground-truth geometry for training.

\textbf{Limitations.} Our temporal routing assumes static scenes, extending it to account for object motion and unreliable correspondences remains future work.

\clearpage
{
    \small
    \bibliographystyle{ieeenat_fullname}
    \bibliography{main}
}

\clearpage
\setcounter{page}{1}
\maketitlesupplementary

\section{Implementation details}
\label{sec:supp:impl-details}

\subsection{Input and output}

\paragraph{Input embedding}
Both streams are normalized and linearly projected to a shared width $d$,
\begin{equation}
  \mathbf{S}_s = \mathbf{W}_\text{sem}\,\mathrm{LN}(\mathbf{F}_s), \quad
  \mathbf{P}_s = \mathbf{W}_\text{geo}\,\mathrm{LN}(\mathbf{G}_s),
\end{equation}
and the evolving state is initialized from the semantic stream, $\mathbf{X}^{(0)}_s = \mathbf{S}_s$, while the geometric embedding $\mathbf{P}$ is computed once and re-read, unchanged, by every attention layer.

\paragraph{Output}
Let $\mathbf{X}^{(B)}_t$ be the evolving state of frame $t$ after the last of the $B$ blocks, output features $\mathbf{Z}_t$ are calculated as follows:
\begin{equation}
	\mathbf{Z}_t = \mathbf{F}_t + \boldsymbol{\gamma} \odot \mathbf{W}_\text{out}\,\mathrm{LN}\big(\mathbf{X}^{(B)}_t\big),
	\label{eq:output}
\end{equation}
where $\boldsymbol{\gamma} \in \mathbb{R}^{C_s}$ is a learned per-channel scale initialized to $10^{-4}$. At initialization $\mathbf{Z}_t \approx \mathbf{F}_t$, so training starts from the features of the 2D visual model.

\subsection{Attention mechanisms}

\paragraph{Multi-stream attention}
Local and warped-temporal global attention share one operator. Queries come from the evolving state, keys fuse the evolving state with the geometric stream, and values are supplied separately.
Consider a query token $i$ with state $\mathbf{q}^\text{state}_i$ and a set of accessible keys $j \in \mathcal{A}$. Each key carries a state part $\mathbf{k}^\text{state}_j$, a geometric part $\mathbf{k}^\text{geo}_j$ and a value source $\mathbf{v}_j$. The operator is
\begin{equation}
\begin{aligned}
  \mathbf{q}_i &= \rho_i\!\big(n_q(\mathbf{W}_q \mathbf{q}^\text{state}_i)\big), \\
  \mathbf{k}_j &= \rho_j\!\big(n_k(\mathbf{W}_k \mathbf{k}^\text{state}_j + \mathbf{W}_g\,\mathbf{k}^\text{geo}_j)\big), \\
  a_{ij} &= \operatorname{softmax}_{j \in \mathcal{A}}\!\big(\mathbf{q}_i^\top \mathbf{k}_j / \sqrt{d_h}\big), \\
  \mathrm{MSA}(\mathbf{q}^\text{state}_i; \mathcal{A}) &= \mathbf{W}_o \textstyle\sum_{j \in \mathcal{A}} a_{ij}\, \mathbf{W}_v\,\mathrm{LN}(\mathbf{v}_j),
\end{aligned}
\label{eq:msa}
\end{equation}
written for a single head. Here $n_q, n_k$ are per-head LayerNorms (QK-norm), and $\rho_i, \rho_j$ is a rotary position embedding (RoPE) at the position of the query and of the key, applied to queries and keys only.
The additive key is equivalent to one linear map of the concatenated streams. The geometric stream therefore influences the output only through the attention weights: it decides where to read, never what is read.
The two attention layers differ only in how they fill the operator's inputs.

\paragraph{Local attention}
For patch token $i$ of frame $s$, the keys are all $N$ patch tokens $j$ of the same frame. Both the query and the keys read the evolving state, and the values read the semantic embedding,
\begin{equation}
\begin{aligned}
  \mathbf{q}^\text{state}_i &= \mathrm{LN}(\mathbf{X}_s(i)), &
  \mathbf{k}^\text{state}_j &= \mathrm{LN}(\mathbf{X}_s(j)), \\
  \mathbf{k}^\text{geo}_j &= \mathrm{LN}(\mathbf{P}_s(j)), &
  \mathbf{v}_j &= \mathbf{S}_s(j),
\end{aligned}
  \label{eq:local}
\end{equation}
with $\mathcal{A} = \{1, \dots, N\}$ and 2D axial RoPE on the patch grid, with patch coordinates normalized to $[-1, 1]$ along the longer side of the grid and base $100$.

\paragraph{Warped-temporal global attention}
For patch token $i$ of query frame $r$, the keys are indexed by the source frame $s$ ($j \equiv s$). Each key is read from frame $s$ at the warped location, and the query is $\mathbf{q}^\text{state}_i = \mathrm{LN}(\mathbf{X}_r(i))$,
\begin{align}
	\mathbf{k}^\text{state}_s &= \mathrm{LN}(\tilde{\mathbf{x}}_{r \leftarrow s}(i)), \label{eq:temporal-key} \\
	\mathbf{k}^\text{geo}_s &= \mathrm{LN}(\tilde{\mathbf{p}}_{r \leftarrow s}(i)), \label{eq:temporal-geo} \\
	\mathbf{v}_s &= \tilde{\mathbf{x}}_{r \leftarrow s}(i), \label{eq:temporal-value} \\
	\mathcal{A}_r(i) &= \{\, s \le r : \nu_{r \to s}(i) = 1 \,\}, \label{eq:temporal-keyset}
\end{align}
with 1D RoPE on the frame index, whose periods are geometrically spaced between $2$ and $64$ frames.

\subsection{Fully supervised variant}
The RGB-D variant (marked with $^\dagger$ in \cref{tab:geometric,tab:semantic,tab:corr-binned}) differs from \textit{main} method only in the way the geometric loss is calculated. The correspondences, the 3D distances $d_{ij}$ and the validity of candidates in \cref{eq:smooth-ap} are computed from the ScanNet sensor depth and ground-truth camera parameters, instead of the VGGT-$\Omega$ predictions. The warped-temporal global attention still routes with the predicted geometry, so the architecture, the inputs and the inference are identical to our method, and no depth sensor is needed at test time.
Since sensor depth and ground-truth poses are metric, the thresholds of the geometric loss are set directly in those units rather than relative to the patch footprint, \ie $\delta_i = 1$\,m, $\tau_\text{pos} = 0.05$ and $\tau_\text{neg} = 0.15$. All other hyperparameters, including the training schedule and the layer of VGGT-$\Omega$ features, are the same as for our main method.

\section{Analysis of video label propagation}
\label{sec:supp:davis}

On DAVIS, our method trails the 2D visual model \cref{tab:semantic}, while it matches or improves on it for ScanNet segmentation. We analyze this drop for the label-free DINOv3 model on all $30$ videos of the DAVIS-2017 validation split, with the protocol of \cref{par:experiments:semantics}. All numbers in this section are means of per-video J\&F, so they differ slightly from \cref{tab:semantic}, which averages over objects.

\paragraph{Which component causes the drop}
We switch off the \emph{warped-temporal global attention} at test time by zeroing the layer scale of its residual branches, without retraining. Local attention and the feed-forward layers are unchanged. This closes $95\%$ of the gap to DINOv3. The temporal attention is therefore the cause of the drop.

To test whether it is caused by object deformation, we split the videos with the DAVIS attribute annotations \cite{perazzi-2016-davis}. The gap is not larger on non-rigid videos ($-10.0$) than on rigid ones ($-13.2$), and the ablation recovers it on both. The largest gaps appear on videos with occlusion ($-16.3$) and scale variation ($-17.4$), both of which make the warp harder to estimate.

\begin{table}[t]
  \centering
  \small
  \setlength{\tabcolsep}{2.5pt}
  \begin{tabular}{@{}l c cc cc@{}}
    \toprule
    & & \multicolumn{2}{c}{Deformation} & \multicolumn{2}{c}{Other} \\
    \cmidrule(lr){3-4} \cmidrule(lr){5-6}
    Method & All & Rigid & Non-rig. & Occl. & Scale \\
    \# videos & 30 & 7 & 13 & 6 & 8 \\
    \midrule
    DINOv3~\cite{simeoni-2025-dinov3} & 80.7 & 82.7 & 81.6 & 78.9 & 72.0 \\
    \textbf{Ours} & 71.3 & 69.5 & 71.6 & 62.6 & 54.6 \\
    Ours, w/o temporal attn. & 80.3 & 82.6 & 80.5 & 78.9 & 70.3 \\
    \midrule
    Gap recovered & 95\% & 99\% & 89\% & 100\% & 90\% \\
    \bottomrule
  \end{tabular}
  \caption{\textbf{DAVIS: test-time ablation of the temporal attention.}
    Mean per-video J\&F on DAVIS, grouped by the DAVIS attributes~\cite{perazzi-2016-davis}; switching off the warped-temporal attention recovers most of the gap to DINOv3 on rigid and non-rigid videos alike.}
  \label{tab:supp:davis-path}
\end{table}

\paragraph{Routing on dynamic scenes}
The warp that defines the key set $\mathcal{A}_r(i)$ (\cref{eq:temporal-keyset}) is computed from the depth and camera poses predicted by VGGT-$\Omega$. It is therefore exact only for a static scene. This not hold for DAVIS. To measure how this affects routing, we replay the evaluation windows and run only VGGT-$\Omega$ and the warp. For every patch of the newest frame that lies inside a ground-truth object, and every earlier frame of the window, we check whether the warped location falls on the same object in that frame. Masks are reduced to the patch grid by majority vote, and every second frame is used as the query.
The warp passes its visibility test for $62.6\%$ of background patches and routes $99.2\%$ of them onto the background. For object patches, only $53.1\%$ pass the test and $89.6\%$ of those land on the same object.
Per video, the share of correctly routed object patches is therefore correlated with the J\&F gap to DINOv3. Videos where the warp routes worst lose the most (\cref{tab:supp:davis-routing}). These are mostly small and fast objects, \eg \emph{bmx-trees} ($13\%$ correctly routed, $-32.1$ J\&F) and \emph{kite-surf} ($29\%$, $-24.4$).

\begin{table}[t]
  \centering
  \small
  \setlength{\tabcolsep}{3pt}
  \begin{tabular}{@{}l ccc@{}}
    \toprule
    Correct object routing & ${\geq}\,0.90$ & $0.75$--$0.90$ & ${<}\,0.75$ \\
    \# videos & 11 & 11 & 8 \\
    Mean correct routing & 0.94 & 0.83 & 0.54 \\
    \midrule
    DINOv3~\cite{simeoni-2025-dinov3} & 83.8 & 86.5 & 68.4 \\
    \textbf{Ours} & 79.0 & 80.3 & 48.5 \\
    Ours, w/o temporal attn. & 83.8 & 86.6 & 66.8 \\
    \midrule
    Ours $-$ DINOv3 & $-4.8$ & $-6.3$ & $-19.9$ \\
    \bottomrule
  \end{tabular}
  \caption{\textbf{DAVIS: J\&F by routing accuracy of the warp.}
    Mean per-video J\&F, with videos binned by the share of object patches the warp routes onto the same object; the gap to DINOv3 grows as routing accuracy drops.}
  \label{tab:supp:davis-routing}
\end{table}

\paragraph{Updates without reliable routing}
Misrouting does not explain the whole gap. Videos with accurate routing still lose $4.8$ J\&F, and the above experiments show that we are able to recover most of it. On \emph{scooter-black}, $91\%$ of object patches fail the visibility test, so they attend only to themselves ($s = r$ is always in $\mathcal{A}_r(i)$). Yet this video still loses a lot with respect to baseline. We conclude that the temporal attention changes tokens even when it has no reliable evidence from earlier frames. Training on static scenes, where the warp is reliable, gives the module no signal to leave such tokens unchanged and we do not stress the model in that regard during training. This marks and important area to tackle in future work.

\section{Limitations and future work}

Our framework assumes that the scene is static, so on dynamic content the temporal attention can degrade the 2D features. A natural remedy is to alter the temporal update by the reliability of the warp. That way tokens without a valid route can fall back to the 2D visual model. Training on dynamic scenes could additionally allow model to learn how to account for such situations from the data itself.

\end{document}